\documentclass[letterpaper,10pt,conference]{ieeeconf}
\IEEEoverridecommandlockouts
\usepackage{amsmath,amssymb,graphicx,booktabs,cite,microtype}
\usepackage[hidelinks]{hyperref}
\hypersetup{pdftitle={InsertHarness: Active Contact Sensing and Seating Verification for Peg-in-Hole Assembly with a Frozen Robot-Use Agent},pdfauthor={Yubo Wang, Yunkai Ma, Fengshui Jing}}
\title{\LARGE\bfseries InsertHarness: Active Contact Sensing and Seating Verification\\for Peg-in-Hole Assembly with a Frozen Robot-Use Agent}
\author{Yubo Wang, Yunkai Ma, and Fengshui Jing%
\thanks{The authors are with the Institute of Automation, Chinese Academy of Sciences, China. Contact \texttt{wangyubo2025@ia.ac.cn}.}
\thanks{Code at \href{https://github.com/AsakiSamaa/InsertHarness}{\texttt{github.com/AsakiSamaa/InsertHarness}}.}}
\newcommand{\mm}{\,\mathrm{mm}}
\newcommand{\N}{\,\mathrm{N}}
\newcommand{\Nm}{\,\mathrm{N\,mm}}
\newcommand{\degA}{^{\circ}}
\newcommand{\xy}{\mathrm{xy}}
\newcommand{\lead}[1]{\textit{#1.}\enspace}
\newcommand{\tabstyle}{\centering\footnotesize\renewcommand{\arraystretch}{1.15}}
\newcommand{\tools}[1]{\texttt{#1}}
\newcommand{\etal}{\emph{et al.}}
\makeatletter
\IEEEaftertitletext{%
  \begin{minipage}{\textwidth}
    \centering
    \includegraphics[width=\linewidth]{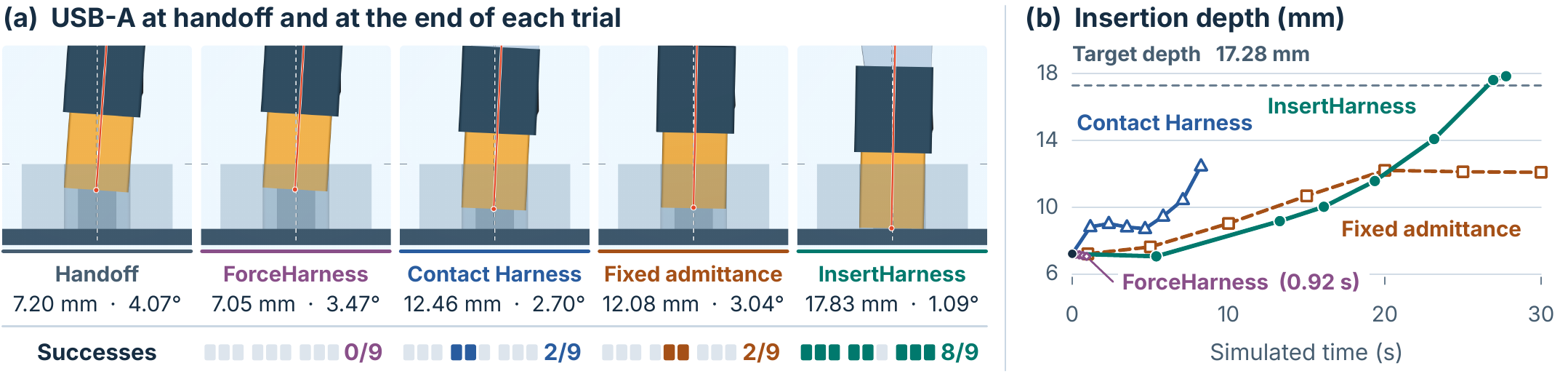}%
    \def\@captype{figure}%
    \caption{Recovery from a shared USB-A stall ($R_y=-4\degA$ in the grasp). (a) Solid and dashed lines mark the part and socket axes. Each view gives depth and tilt. The bottom row marks successes on nine development starts. Each triplet shows $3.5\degA$, $4\degA$, and $5\degA$ for one connector (USB-A, Type-C, then two-prong plug). (b) Lines connect sampled depths for this USB-A case until each method stopped. Only InsertHarness reached the depth threshold. We used local adaptations of ForceHarness and Contact Harness. The ForceHarness probe stopped at the workspace limit after 0.92~s.}
    \label{fig:teaser}
  \end{minipage}\medskip}
\makeatother
\begin{document}
\maketitle
\thispagestyle{empty}
\pagestyle{empty}

\begin{abstract}
A peg that stops advancing may be wedged against a wall or fully seated. We present InsertHarness, a tool interface that lets a frozen vision--language agent test which way to move and whether to stop. For recovery, the robot probes opposite directions about an estimated tip, preserving the load change during each excursion and the drift after return. For verification, it can unload and retouch the apparent stop, then test lateral resistance while maintaining its grasp. We evaluate recovery from partial insertion in three simulated connector tasks. Across nine common starts with identical motion options, the agent recovered 0/9 with either instantaneous wrench interface, 3/9 with motion history, 8/9 with phase-indexed raw probe samples, and 9/9 with structured probe responses. On 18 new paired starts with randomized grasp and fixture offsets, InsertHarness met the terminal insertion criteria in 14 cases, compared with one for tuned fixed admittance. In a follow-up on the same starts with active verification, the agent correctly confirmed 13 of 14 physical successes (92.9\%), up from 3 of 14 in the original evaluation. The results highlight the value of observing a probe before it returns and checking a stop before declaring completion.
\end{abstract}

\section{Introduction}
Peg-in-hole assembly includes fitting shafts, mating connectors, and inserting several pins into a common housing. The robot must locate the opening, guide the part through the rim, and advance it to its final depth. A grasp error can affect each step differently. A small lateral offset can stop the tip at the rim. A tilted connector can clear the rim and bind farther inside. Once the socket hides the tip, the same visible pause can also mean that the part has reached its seat (Fig.~\ref{fig:teaser}).

Classical assembly methods exploit contact to compensate for pose error. Compliance lets the part yield to a guiding surface, and force control regulates the load as the robot advances~\cite{whitney1982,raibert1981,hogan1985}. These methods work well when the contact geometry turns a measured force into a predictable corrective motion. After partial entry, forces at different locations can produce similar wrist readings~\cite{qiao1993,newman}. Limiting the load still leaves the robot to choose a rotation direction.

Learning-based methods use experience to associate images, motion, and contact forces with useful actions~\cite{lee2020,forge2025,sidiff2026}. Exploratory demonstrations improve insertion under tight clearances~\cite{finest}. Yet an approach trajectory that ends in a smooth insertion supplies little evidence about a grasp that binds after entry. Training a policy to use probing also requires deciding when to excite the contact and what to retain from the motion~\cite{fan2026}.

Robot-use agents (RUAs) offer a way to make those choices during an attempt. A model can request an observation, invoke a bounded skill, and use the result to choose its next action~\cite{openrua,fastrua,forceharness,contact}. Suppose the robot rotates a plug slightly, then returns. The load may fall on the way out and recover on the way back. A summary of net motion and final force can hide the very response that would have justified a correction. Conversely, a large force with little motion can arise both at a hard stop and in a jam. Treating every stall as completion risks leaving the plug partially inserted.

\begin{figure*}[t]
\centering
\includegraphics[width=\textwidth]{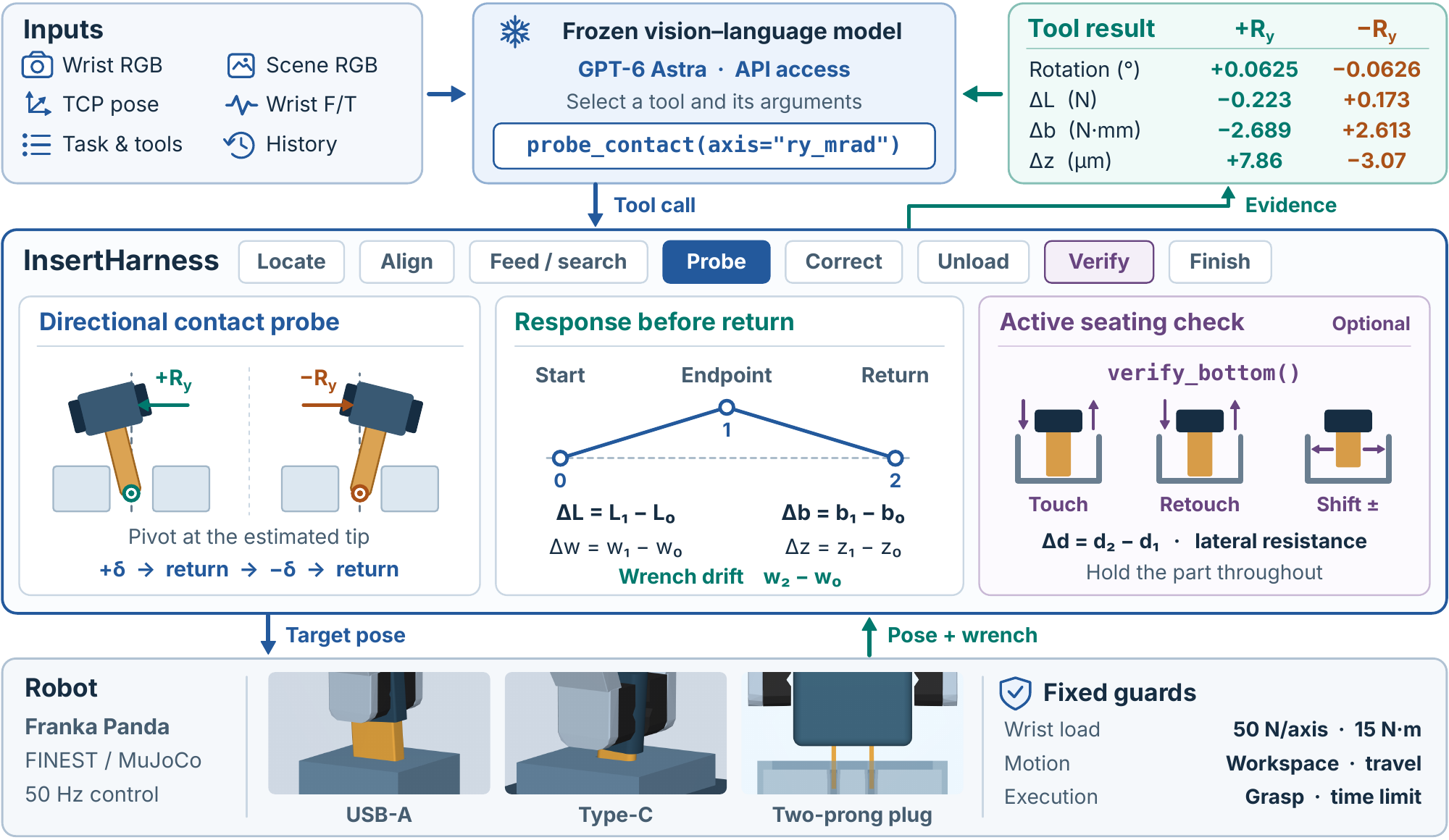}
\caption{InsertHarness. Blue arrows carry commands and teal arrows carry observations. The model selects a diagnostic motion. The controller tests the two signs of an axis, recording the start (0), outward endpoint (1), and return (2) of each excursion. The upper right shows measurements from the $R_y$ trials of a two-axis tilt probe on the $3.5\degA$ two-prong development case. The call uses the current single-axis notation. The agent subsequently requested a separate $+R_y$ correction. The purple panel shows the optional seating check used in the follow-up. The lower strip shows illustrative FINEST renders and the recovery study's guards. Angles in the schematic are exaggerated. The layout follows the command and observation paths of ForceHarness~\cite{forceharness}.}
\label{fig:system}
\end{figure*}

We therefore give the agent two physical tests in a common interface (Fig.~\ref{fig:system}). A \emph{directional probe} measures what changes during each of two opposite excursions. A separate \emph{seating check} tests whether a stop recurs after unloading and how the part responds to small lateral displacements. The agent uses the measurements to correct, advance, probe again, or finish. A visual estimate of the held tip provides a common reference for moments and rotations, so the same tools can accommodate different grasp offsets.

We make three contributions.\nopagebreak[4]
\begin{itemize}
\setlength{\itemsep}{2pt}\setlength{\parsep}{0pt}
\item We develop a common peg-in-hole interface that ties visual estimates of the grasp and opening to guarded search, feed, unloading, and correction. It separates the agent's tool choice from the robot's fast control loop.
\item We expose directional probing and active seating verification as distinct tools. The former separates outward response from return drift. The latter checks repeated contact and lateral resistance without releasing the part.
\item We compare five feedback interfaces under the same motion options, evaluate the complete recovery system on independently randomized starts, and measure how often the agent recognizes physical success.
\end{itemize}
The experiments begin at a verified stall with the part already held. They assess recovery on three connector geometries under fixed grasp errors. They leave pickup and rim search for separate evaluation.

\section{Related Work}
\subsection{From Compliant Insertion to Contact Diagnosis}
Whitney's analysis of remote center compliance explains how a suitable compliance center converts contact into self-alignment~\cite{whitney1982}. Hybrid position/force control assigns motion and force constraints to different task directions~\cite{raibert1981}. Impedance control specifies how the manipulator responds to interaction~\cite{hogan1985}. For insertion, a spiral search can find the opening, and a force--torque classifier can identify when the peg reaches it~\cite{jasim2014}. Once engaged, the robot can alternate moment-guided reorientation with axial motion~\cite{zhang2017twophase}. These stages expose different uncertainties. Detecting entry leaves the angle and remaining travel unresolved.

The wrench is particularly difficult to interpret when angular and lateral errors coexist~\cite{qiao1993}. Newman \etal~\cite{newman} use the history of force and moment to resolve ambiguities during search. Lee and Asada~\cite{lee} correlate imposed perturbations with reaction forces to seek a direction that reduces insertion force. Morrow \etal~\cite{morrow1995} detect seating from a motion constraint revealed by dither. More recently, interactive compliant motions have been used to localize a hole and exploit its constraints during insertion~\cite{chen2025}. These results motivate our distinction between a motion intended to improve alignment and a motion intended to measure the response to a candidate correction.

\subsection{Learning to Use Contact and Exploration}
Visuohaptic representation learning combines the complementary information available before and after contact~\cite{lee2020}. SI-Diff generates force commands for search and precision insertion~\cite{sidiff2026}. InsertAnything studies transfer across geometries using force feedback and simulated training~\cite{insertanything2026}. FORGE learns a force-conditioned policy and predicts success to end execution~\cite{forge2025}. FINEST varies exploratory demonstrations and force feedback independently, showing why information in the demonstration and information available during execution both matter~\cite{finest}.

Recent work makes data collection itself part of the policy. Kim and Rodriguez~\cite{kim2022} stabilize contact to estimate external constraints for a learned insertion policy. BayesContact selects probes by expected information gain over pose hypotheses~\cite{bayescontact2026}. Fan \etal~\cite{fan2026} couple force and achieved displacement, trigger task-specific probes, and retain their responses for a trained vision--language--action policy. We focus on a different decision point. Given a frozen agent that can already request a probe, how much of the resulting motion must the tool expose? Our comparison keeps the action set fixed and changes access to phase-specific evidence.

\subsection{Robot-Use Agents for Contact Tasks}
OpenRUA lets a coding agent build feedback loops through native ROS~2 interfaces~\cite{openrua}. Robot agents can also compose registration, touch search, and tilted entry for assembly~\cite{rax2026}. Fast-RUA moves spatial calculations into tools and uses supervised and reinforcement learning to reduce decision latency~\cite{fastrua}. Here the model weights remain fixed, and the controller handles contact at a higher rate than the model makes decisions.

ForceHarness provides self-terminating primitives and translates force traces into physical measurements~\cite{forceharness}. Its insertion tools summarize advance and lateral load, which are useful for a forward push. During a reversible rotation, those summaries can discard the distinction between the two excursions. Contact Harness combines visual, force, and tactile observations with compliant execution~\cite{contact}. Its simulated insertion example reverses a trial tilt and checks stability after a further push and release. Our setting keeps the grasp closed. We isolate the information inside a reversible probe and provide an explicit test for a repeatable stop under that constraint.

\section{InsertHarness}
\subsection{An Interface for Insertion Under Grasp Uncertainty}
A robot holds a rigid part whose pose relative to the jaws is uncertain. The goal is to mate it with a selected opening while maintaining the grasp. The hand pose alone cannot specify the tip pose. We therefore represent the opening and the hand-to-tip transform separately. The estimated tip may be the end of a cylindrical peg, the center of a rectangular connector face, or the midpoint of a pair of prongs.

Figure~\ref{fig:system} shows the decision loop and Table~\ref{tab:menu} lists the decisions it supports. At step $k$ the agent receives a task description, camera images, the measured tool center point (TCP) pose, and the available contact observations. It selects a tool and parameters. A controller executes the request subject to fixed limits and returns a record of measured motion, load, and the reason for stopping. The agent can inspect previous results before choosing another action. Neither the simulator's contact points nor its success flag enter this loop.

\lead{From observation to motion}
The current implementation exposes two top-level calls. \tools{run\_plan} submits an ordered list of tool requests along with the agent's evidence and intent. A plan can combine steps when the next step does not depend on an unseen result. To choose a direction using a probe, the agent waits for the result and submits a new plan. \tools{finish} ends the session and records the agent's conclusion. Optional labels such as \tools{rim\_blocked}, \tools{tilt\_jam}, and \tools{bottomed} document a hypothesis. A label alone neither moves the robot nor determines the score.

\begin{table}[t]
\caption{Decisions supported by the current tool interface. Each row is available independently when its motion prerequisites hold.}
\label{tab:menu}
\tabstyle
\begin{tabular*}{\linewidth}{@{\extracolsep{\fill}}p{.24\linewidth}p{.69\linewidth}@{}}
\toprule
Question & Measurements and actions\\
\midrule
Where is the tip? & Measure the held part and select the TCP. Locate the opening and select a visual or touched rim datum.\\
Can it advance? & Establish a wrench reference, seek contact, search at the rim, or feed. Read travel and the stop window.\\
Which way helps? & Probe a selected axis in both directions. Inspect motion and wrench changes, then request a one-way correction or unload.\\
Is it seated? & Inspect alignment and visual depth. Optionally repeat contact and test lateral resistance. Report an outcome.\\
\bottomrule
\end{tabular*}
\end{table}

\lead{Execution boundaries}
The controller checks grasp retention, feedback validity, workspace, stroke, elapsed time, and loads. A local abort can discard pending motions and return the measurements collected so far. A severe violation locks motion. Recording action status, motion permission, and session status separately lets the agent distinguish an interrupted probe from a failed assembly. An executed command can also end short of its target.

\lead{Code and scope}
The \href{https://github.com/AsakiSamaa/InsertHarness/tree/1ea685bd4692fb6dcab99510692d4ed833f479ff}{InsertHarness implementation} (revision \texttt{1ea685b}) builds on Fast-RUA and HexaShell. It includes a JAKA station adapter and eight FINEST part types. In addition to the three connectors evaluated here, it supports circular, triangular, square, pentagonal, and octagonal pegs in simulation. We evaluate recovery on the three connectors. The experiments use the earlier recovery implementation, which reused the ForceHarness client and tool protocol. We describe their common measurement design below and specify the experimental controller separately in Sec.~\ref{sec:protocol}. This distinction matters because the current interface accepts individual axes and short plans, whereas the recovery study grouped several axes into one call.

\subsection{Referencing Contact to the Held Part}
The FINEST visual front end uses wrist RGB-D and hand telemetry. It fits the support plane and opening contours and estimates the visible part axis and tip. A pair of slots defines a midpoint and a direction. For a polygonal section, a symmetry-aware orientation estimate prevents a change of equivalent face from appearing as a large yaw error. A nearly circular section does not constrain yaw. The simulator front end uses image regions and appearance cues specific to the rendered scenes.

The agent can inspect a candidate before making it the reference. In particular, \tools{measure\_tip} estimates a hand-fixed lever, and \tools{set\_tcp} activates the selected measurement. The opening and depth datum can be selected separately. Changing the TCP invalidates the associated wrench reference and contact history, so a load measured about one point is not silently compared with a load measured about another.

Let $g$ and $s$ be the grip center and the origin about which torque is reported, in base coordinates. Let $R$ map hand coordinates to the base, $\ell$ be the estimated grip-to-tip vector in the hand frame, and $\hat o$ the estimated opening origin. For the horizontal fixtures used here, $Q=\mathrm{diag}(1,-1,-1)$ maps base vectors to the insertion frame $H$. Positive $z$ points into the socket. With lengths in millimeters,
\begin{equation}
 \hat t=g+R\ell,\qquad p=Q(\hat t-\hat o),\qquad z=p_z .
 \label{eq:tip}
\end{equation}
We express the environment-on-part force $f$ and moment $\tau$ in base axes after subtracting a free-space reference. The force is in newtons and the moment in newton meters. The wrench $w=(F,M)$ at the estimated tip is
\begin{align}
 F &= Q f, \nonumber\\
 M &= Q\big[1000\,\tau-(\hat t-s)\times f\big].
 \label{eq:wrench}
\end{align}
The factor 1000 converts torque to $\mathrm{N\,mm}$. We retain the signed components together with compression $c=-F_z$, lateral load $L=\|F_{\xy}\|_2$, and bending magnitude $b=\|M_{\xy}\|_2$.

A grasp error affects sensing as well as motion. For a lever error $\epsilon$ at fixed hand pose and wrist wrench, (\ref{eq:wrench}) gives
\begin{equation}
 \delta M=-Q\big[(R\epsilon)\times f\big],\qquad
 \|\delta M\|_2\leq \|\epsilon\|_2\,\|f\|_2.
 \label{eq:bias}
\end{equation}
Even an exact wrench at the correct reference point is a resultant. Opposing wall forces can grow while their sum decreases. Thus a small $L$ alone cannot distinguish a loose fit from two loaded walls. The agent can instead ask how the load changes under a particular motion.

\subsection{Directional Probes and Response History}
For a chosen translation or rotation axis, \tools{probe\_contact} establishes preload, makes a small positive excursion, returns, then repeats in the negative direction. A rotation uses a remote center of motion (RCM) at the estimated tip. The ordering is fixed. Each sign has its own measured start because the first return can leave residual load. In the current interface the agent selects $X$, $Y$, $R_x$, or $R_y$. Default excursions are $0.02\mm$ or 1\,mrad. The controller holds the axial position command during the test so the reaction force is free to vary.

For one sign, let $i=0,1,2$ index the start, outward endpoint, and return. Let $U_i=QR_i$ be the hand orientation in $H$, and let $\rho_{i0}$ denote the rotation vector of $U_i U_0^\top$ in milliradians. We record the measured excursion and residual motion as
\begin{align}
 \Delta u&=(p_1-p_0,\rho_{10}), & r_u&=(p_2-p_0,\rho_{20}),\nonumber\\
 \Delta w&=w_1-w_0, & r_w&=w_2-w_0 .
 \label{eq:delta}
\end{align}
The response for axis $j$ and sign $\sigma$ is
\begin{equation}
 \mathcal R_{j,\sigma}
 =\big(\Delta u,\Delta w,\Delta L,\Delta b,\Delta z,r_u,r_w,q\big)_{j,\sigma}.
 \label{eq:response}
\end{equation}
Here $\Delta L=L_1-L_0$, $\Delta b=b_1-b_0$, $\Delta z=z_1-z_0$, and $q$ records measurement quality, including stability and contact retention. Taking the difference of magnitudes preserves whether the load increased or decreased. The magnitude of the difference would lose that sign.

\lead{Why the endpoint matters}
Consider a reversible probe with $w_2=w_0$. The return residual is zero for every possible value of $w_1$. A tool that reports only this residual cannot distinguish an excursion that unloaded the part from one that loaded it. The outward change resolves that particular ambiguity. If the return drifts, the individual measurements still describe their own excursions, but the two signs may no longer sample the same contact configuration. A loss of preload can also lower $L$ and $b$. The agent therefore receives the measured motion and quality flags alongside the changes.

\lead{Separating history from an intervention}
Ordinary motion history reports what happened when the robot tried to advance or correct. The signed record preserves what happened \emph{within} an intentional test, even if the part ended near its original pose. In the current implementation, \tools{get\_contact\_response} exposes up to ten recent motion records and eight probe legs. A rejected request supplies no new measurement. An incomplete return is flagged, and missing observations are not imputed as zero.

\subsection{Choosing and Executing a Correction}
A probe returns evidence without automatically choosing a direction. For example, in Fig.~\ref{fig:system}, $+R_y$ reduced lateral and bending loads while $-R_y$ raised both. The agent chose a positive rotation in a subsequent call. It can also seek more evidence, unload, or resume feeding. Progress during the next feed helps establish whether unloading restored mobility.

For a rotation $A$ expressed in base axes and a requested displacement $v$ of the tip, the required grip translation follows from (\ref{eq:tip}),
\begin{equation}
 \delta g=v+(I-A)R\ell .
 \label{eq:rcm}
\end{equation}
Setting $v=0$ fixes the estimated pivot. If the true lever is $\ell+\epsilon$, the residual tip displacement under perfect tracking is $(A-I)R\epsilon$. Thus a grasp offset affects both the interpreted moment in (\ref{eq:bias}) and the actual pivot. The measured TCP trajectory remains part of the tool result even for a nominally pure rotation.

The current \tools{apply\_correction} command selects a signed axis and optionally a magnitude. The local controller enforces motion limits. The default correction amounts are $0.04\mm$ and 2\,mrad, capped at $0.2\mm$ and 10\,mrad or a tighter station limit. A feed can pause axial advancement at the resistance threshold while retaining lateral compliance. A separate \tools{unload\_contact} command relieves the measured load within a bounded stroke. These operations make it possible to reconsider an uncertain state without committing to a contact classification.

\subsection{Active Verification of Seating}
A robot may repeatedly encounter resistance above the required depth. A second observation at the same pose can simply reproduce the same ambiguity. The optional \tools{verify\_bottom} tool changes the load and tests the contact again while holding the part.

\lead{Axial repeatability}
The controller presses along the insertion axis and records the depth $d_1$ at the resistance threshold. If the part is already loaded, the current point supplies $d_1$. The tool then removes the commanded preload and attempts an independent second touch. Both presses share a single $2\mm$ downward limit relative to the initial position. Each relief is limited to $0.40\mm$. Only an independent recontact with a valid depth datum yields $d_2$ and $\Delta d=d_2-d_1$. Otherwise these two fields are unavailable.

\lead{Lateral constraint}
After relief, the robot translates in both directions along the horizontal projection of the jaw opening axis and returns after each shift. Each outward command is bounded by $0.10\mm$. Presses and shifts stop at a resistance threshold of at most $1\N$, subject to the other guards. The tool reports achieved travel, opposing load, and stop reason for each segment.

\lead{Interpreting the result}
The agent can compare the two depths and lateral resistance with earlier progress and the remaining visible length. For a nearly upright peg of measured length $\hat l$ and cap height $h$ above the rim, the visual depth estimate is $\hat l-h$. An occluded cap leaves this cue unavailable. A repeatable contact far above the expected seat is evidence for a persistent obstruction. Even two consistent touches cannot rule out a stable wedge without additional evidence. The tool supplies no binary verdict, and neither a successful call nor a depth estimate opens the gripper.

The distinction between repeatability and absolute depth follows directly from the measurement model. Write $d_i=d_i^\star+\beta+\eta_i$ for touch $i$, where $d_i^\star$ is physical depth, $\beta$ is a shared rim-height error, and $\eta_i$ collects errors specific to that touch. Then
\begin{equation}
 \Delta d=(d_2^\star-d_1^\star)+(\eta_2-\eta_1).
 \label{eq:retouch}
\end{equation}
The common datum error cancels even if both absolute depths are biased. A shallow wedge that repeats at the same depth also yields a small $\Delta d$. This is why the interface preserves absolute depth, prior travel, and lateral resistance alongside the difference.

\section{Experimental Design}\label{sec:protocol}
We ask three questions. Which measurements help an agent choose a correction when it can already probe? Does the complete system recover on new grasps and fixture positions? Once the robot has succeeded physically, can the agent recognize that outcome? The first question uses a controlled feedback study. The second compares complete systems. The third reuses the held-out starts for a follow-up evaluation.

\subsection{Constructing a Partially Inserted Stall}
We use the USB-A, USB Type-C, and two-prong plug tasks in FINEST~\cite{finest} with a Franka Panda simulated in MuJoCo~\cite{mujoco}. A rigid constraint maintains the initial grasp. During setup, we use simulator geometry to center the true tip or prong midpoint over the opening while preserving the prescribed tilt. After visual measurement and wrist bias estimation, the controller descends in $0.05\mm$ increments until the resultant force reaches $3\N$, then holds.

Handoff requires a valid simulation, stable contact, axial compression above $0.35\N$, true insertion depth above $0.5\mm$, tilt above $1\degA$, and less than $0.01\mm$ absolute depth change over the preceding 120\,ms. We exclude overload and already successful states. A short stall can still clear under further feeding, which is why the controller comparison begins from exactly the same state.

The agent is told that entry has occurred and progress has stopped. It receives neither the true tilt nor the reason for the stall. The target depth, actual grasp transform, contact distribution, and ground-truth socket pose are withheld. Two pre-contact wrist RGB-D views provide the estimated opening and lever. The recovery implementation fits the visible axis, estimates tip extent from the 99.4th percentile of inlier projections, and fuses consistent views. The agent receives current and preceding external and wrist RGB images at $640\times480$ resolution. Offline side views in Fig.~\ref{fig:teaser} are excluded.

\subsection{Recovery Controller and Model}
We use a frozen GPT-6 Astra model with low reasoning effort and no task-specific weight updates. The physical loop runs at 50\,Hz. Simulation pauses during model inference. A probe batch can exercise $Z$, $(X,Y)$, $(R_x,R_y)$, $(X,R_y)$, or $(Y,R_x)$ in sequence. Commanded excursions per sign are $0.022\mm$ axially, $0.08\mm$ laterally, and 1\,mrad rotationally. The model selects the axis set. The controller sets the amplitudes and collects measurements.

\lead{Measurement quality}
The recovery experiments summarize six samples per window using median position and wrench and a mean rotation. The 95th percentile of absolute deviation must stay within $0.013\mm$, $0.23$\,mrad, $0.13\N$, and $4\Nm$ per component, respectively. The controller checks continued contact using a three-sample mean compression threshold of $0.12\N$. A drifted or interrupted trial may retain useful observations while invalidating a common local fit.

\lead{Correction magnitude}
For tilt recovery, the agent supplies a nonzero direction in the $R_x,R_y$ plane. The experimental controller normalizes it and sets the angle. When the selected channels support a reliable two-axis fit $\Delta M_{\xy}\simeq J_\theta\Delta\theta$, it solves $J_\theta e=M_{\xy}$ and uses $\|e\|_2$ as a local step scale. This fit requires stable, sufficiently excited trials of both signs, a well-conditioned matrix, and a negative definite symmetric part. The apparent imbalance $e$ need not equal the grasp tilt. In the absence of a usable fit, the controller requests
\begin{equation}
 a=0.3\, b_{\rm last}\quad \text{mrad},\qquad b_{\rm last}>0.8\Nm ,
 \label{eq:gain}
\end{equation}
where $b_{\rm last}$ is the numerical bending magnitude in $\mathrm{N\,mm}$ at the last pre-correction sample. If neither estimate is available, the motion is refused. After a $0.2\mm$ withdrawal, the controller uses (\ref{eq:rcm}) to rotate about the new commanded tip. The current single-axis tool reports a provisional scalar fit for diagnosis and permits an explicit bounded step.

\lead{Feed and limits}
In the experimental controller, $\delta z_k$ is the axial increment and $q_k$ the planar compliance offset in millimeters at control step $k$. Using forces in newtons,
\begin{align}
 \delta z_k &= \operatorname{clip}\big(0.035(1.4-c_k),-0.035,0.065\big),\nonumber\\
 q_{k+1} &= \Pi_{0.35}\big(0.999q_k+0.004F_{\xy,k}\big),
 \label{eq:feed}
\end{align}
where $\Pi_r$ projects onto a disk of radius $r$ in millimeters. More than 24 steps without a $0.07\mm$ improvement in best depth return control to the agent. The tested wrist limits are $50\N$ per force component and $15$\,N\,m on the torque norm. The estimated tip target must stay within a $5\mm$ lateral radius of the estimated opening. These are simulation settings. The current station controller uses a different threshold-based feed law.

\subsection{Feedback Study on Nine Development Starts}
We cross three connector types with three nominal tilt magnitudes ($3.5\degA$, $4\degA$, $5\degA$) using scene seed 246801. The hand-frame perturbation is $-R_y$ for each USB connector and $+R_x$ for the plug. In this grasp the plug correction is about $Y$ in $H$. We replay the same handoff for each condition in Table~\ref{tab:feedback}. We hold camera and pose access, instructions, model, motion tools, and budgets fixed. The agent receives one tool choice per turn, with up to 52 turns, three probe batches, ten corrections, ten feeds, and two additional observations. The feed budget includes contact recovery and spiral search. A lateral test can consume both a probe and a correction. The development study has no additional 30\,s motion cap.

\begin{table}[t]
\caption{Contact feedback supplied to the frozen agent. The labels follow the experiment logs. F and E extend D in parallel.}
\label{tab:feedback}
\tabstyle
\begin{tabular*}{\linewidth}{@{\extracolsep{\fill}}lp{.83\linewidth}@{}}
\toprule
ID & Information visible after a tool call\\
\midrule
B & Current raw six-axis wrench at the wrist.\\
C & Current tip wrench, signed components, and load magnitudes.\\
D & C plus ordinary motion history, including changes in load and achieved progress.\\
F & D plus raw TCP pose and wrist wrench at the start, endpoint, and return of each signed probe.\\
E & D plus tip-referenced signed changes in (\ref{eq:response}), drift and quality flags, and any accepted local fit.\\
\bottomrule
\end{tabular*}
\end{table}

We rebuild the model context each turn. B and C exclude past load values and explanations that would reveal them. D can observe the state after a probe but lacks its intermediate measurements. F supplies the raw samples with phase boundaries, so it already tells the agent which observations belong together. E additionally changes the reference point, computes differences, and supplies quality checks. We use one rollout per condition per start, including one F rollout collected previously under the same protocol.

\subsection{Paired Evaluation on New Starts}
We generate one independent seed for every connector and signed hand-frame tilt in $\{\pm 3.5\degA,\pm 4\degA,\pm 5\degA\}$, for 18 starts in two batches. Fore--aft and height offsets in the hand vary by up to $2\mm$ each. The fixture moves by up to $15\mm$ along each horizontal axis. Camera extrinsics are perturbed by $0.5\mm$ translation and $1\degA$ rotation in random directions. Depth noise has standard deviation $0.6\mm$ with 1\% missing samples. All starts passed screening on the first draw. The controller axes follow the grasp transform. A hand-frame pitch maps principally to $R_y$ for USB-A and Type-C and $R_x$ for the two-prong plug in this evaluation.

We compare E with the zero-stiffness fixed-admittance baseline used by Zhang \etal~\cite{zhang}. Its Cartesian displacement $x$ follows $M_a\ddot x+B_a\dot x=f_{\rm ext}-f_d$, where $M_a$ and $B_a$ are diagonal virtual inertia and damping matrices and $f_{\rm ext}$ and $f_d$ denote measured and desired wrenches. We tune the coefficients on development cases, then freeze them for both held-out batches. For translation, the per-axis values are $60$\,kg and $600$\,N\,s/m, with a speed cap of $3.3$\,mm/s. For rotation, they are $0.143239$\,kg\,m$^2$ and $1.432394$\,N\,m\,s/rad, with a cap of $3.96\degA$/s. The comparator targets $1.5\N$ compression and stops at $6\N$ axial force. We evaluate the fixed law only.

Both systems receive the same initial state and sensor history, the same common wrist guards, and at most 30\,s of simulated motion. The held-out agent obtains a local state summary automatically, avoiding a model round trip solely to read it. We count the handoff as the experimental unit. A controller cycle, a tool call, and a later replay of the same start do not add independent observations.

\subsection{Physical Success and Confirmation}
Let $P_i$ indicate that trial $i$ ends in a valid simulation with eight consecutive control samples satisfying the task's geometric and mating-phase conditions. USB-A and Type-C require root planar error below $2.5\mm$ and depth greater than $17.28\mm$ and $8.928\mm$, respectively. For the plug, the shallower prong must reach $14\mm$, the depth gap must be at most $0.75\mm$, the tip planar error at most $1\mm$, and tilt at most $5\degA$. We also record whether a qualifying eight-sample window occurred \emph{at any time}.

Let $A_i=1$ denote an affirmative completion report by the agent. For $n$ trials we measure
\begin{equation}
 S_{\rm phys}=\frac{\sum_i P_i}{n},\qquad
 R_{\rm conf}=\frac{\sum_i P_i A_i}{\sum_i P_i}.
 \label{eq:metrics}
\end{equation}
The second measure is recall among physical successes. A timeout without an affirmative report receives $A_i=0$. In a follow-up we revisit the same 18 starts with active bottom verification enabled. We report the aggregate confirmation result separately from the original paired trajectories.

\section{Results}
\subsection{Which Feedback Changed the Next Action?}
Every condition executed probes on all nine starts. The clearest difference was whether the agent subsequently requested a one-way rotation. Neither instantaneous interface produced a completed RCM correction. Ordinary history led to corrections on four starts. With access to the outward probe samples, the agent corrected on all nine starts in both F and E (Table~\ref{tab:development}).

\begin{table}[t]
\caption{Recovery on the same nine development starts. Probe batches and completed RCM corrections are totals. Each connector contributes three starts.}
\label{tab:development}
\tabstyle
\begin{tabular*}{\linewidth}{@{\extracolsep{\fill}}lrrrrrr@{}}
\toprule
Feedback & Probes & RCM & USB-A & Type-C & Plug & Total\\
\midrule
B\quad Wrist & 9 & 0 & 0/3 & 0/3 & 0/3 & 0/9\\
C\quad Tip & 17 & 0 & 0/3 & 0/3 & 0/3 & 0/9\\
D\quad History & 19 & 9 & 1/3 & 2/3 & 0/3 & 3/9\\
F\quad Samples & 18 & 42 & 2/3 & 3/3 & 3/3 & 8/9\\
E\quad Changes & 18 & 41 & 3/3 & 3/3 & 3/3 & \textbf{9/9}\\
\bottomrule
\end{tabular*}
\end{table}

Phase-indexed raw samples accounted for most of the observed gain over ordinary history. F recovered five more starts than D. E recovered one more than F, the USB-A case at $5\degA$. One discordant pair provides little evidence for a reliable advantage of computing signed differences over supplying all three raw samples. E used 268 model turns in this set, compared with 285 for F. Its first correction occurred at mean turn 7.56, compared with 9.33 for F.

An accepted local linear model was rare. Only two of E's 18 probe batches yielded a valid fit. One of 41 corrections used the angular fit to determine its magnitude. The other 40 used (\ref{eq:gain}). The available evidence therefore supports retaining directional measurements even when a local fit is unavailable. It does not establish a benefit from estimating the local matrix.

\subsection{A Shared Probe Followed by Different Decisions}
The $3.5\degA$ two-prong development case provides a direct comparison. B, C, D, and E selected the same first tilt probe and followed the same physical trajectory through its return. The positive rotation about $Y$ reduced $L$ by $0.223\N$ and $b$ by $2.689\Nm$. The negative rotation increased them by $0.173\N$ and $2.613\Nm$ (Fig.~\ref{fig:system}). The signed difference in axial response was only $10.93\,\mu\mathrm{m}$. The opposing load changes supplied a clearer directional cue.

After the return, D resumed feeding and later probed again. E requested a $+R_y$ correction. The controller commanded $0.724\degA$ and the agent then resumed feeding. The shallower prong reached $14.724\mm$ with a $0.615\mm$ gap. In D, it reached $13.653\mm$ with a $0.772\mm$ gap, missing both criteria. B stopped after observing again, at $11.615\mm$, and C fed to $13.647\mm$. This example holds motion fixed through the first probe. Subsequent contacts differ because the agents chose different actions.

\begin{figure*}[t]
\centering
\includegraphics[width=\linewidth]{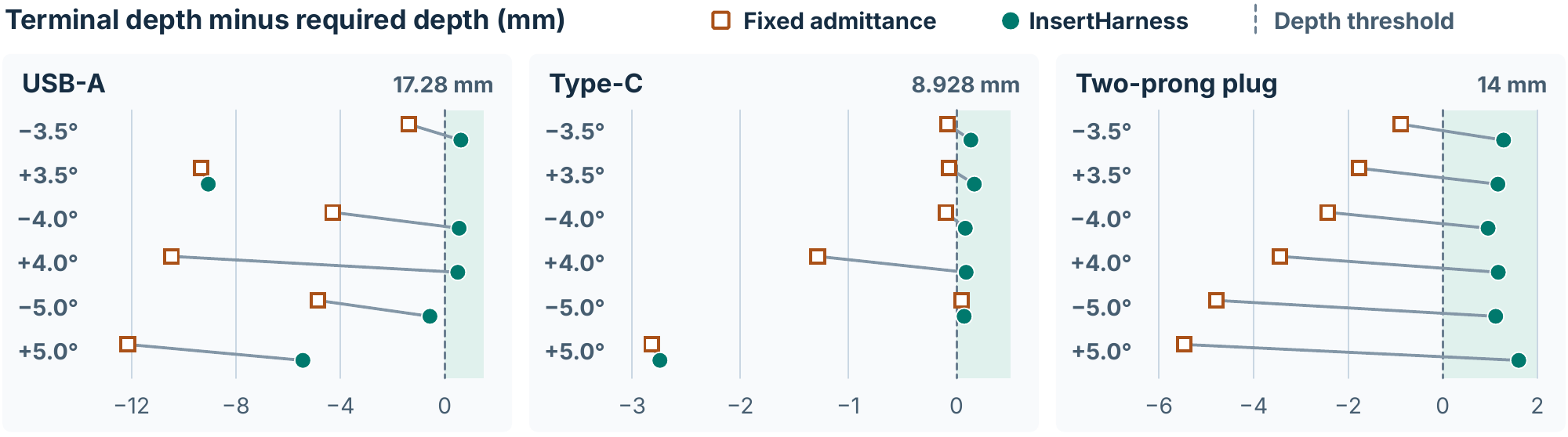}
\caption{All 18 held-out pairs. Each line links two terminal depths for the same handoff. The zero line is the indicated connector's depth requirement. Shading indicates positive margin. Each panel uses its own horizontal scale. Labels give nominal hand-frame tilt, and plug depth refers to the shallower prong. The simulator also evaluates orientation, alignment, and persistence.}
\label{fig:depths}
\end{figure*}

\subsection{Comparison on Matched Development Starts}
We matched the nine development starts across four methods by connector, tilt setting, seed, initial depth, and initial tilt (Fig.~\ref{fig:teaser}). The three agents shared a model and initial sensor observations. InsertHarness recovered 8/9 starts. The ForceHarness adaptation recovered 0/9. The Contact Harness adaptation and tuned fixed admittance each recovered 2/9. These runs used different stopping rules and were separate from the feedback study in Table~\ref{tab:development}.

In the ForceHarness adaptation, all nine first probes reached the local workspace guard before the expected contact event. The initial load filter suppressed contact detection at an already loaded handoff. An offline diagnostic changing that filter restored the event on all nine first probes. The diagnostic ended there, so insertion performance with the revised filter is unknown. The Contact Harness adaptation used its in-contact stage with wrist-derived tip moments in place of fingertip arrays and omitted the release and final push. Both successes were on Type-C. These figures describe compatibility with our handoff and adapters. They cannot rank the original systems on their native tasks.

\subsection{Does Recovery Transfer to New Starts?}
InsertHarness met the terminal criteria on 14/18 held-out starts (77.8\%), compared with 1/18 (5.6\%) for fixed admittance. Thirteen pairs favored InsertHarness, one succeeded with both methods, and four failed with both. Under independent starts and equal probabilities for either direction of discordance, an exploratory two-sided exact McNemar test gives $p=2(1/2)^{13}=0.000244$. The difference of 72.2 percentage points compares two complete systems with different motion primitives, load targets, and stopping rules.

\begin{table}[t]
\caption{Paired outcomes on held-out starts. Continuous quantities are medians across all 18 trials per system, including failures.}
\label{tab:heldout}
\tabstyle
\begin{tabular*}{\linewidth}{@{\extracolsep{\fill}}lrr@{}}
\toprule
Measure & Fixed admittance & InsertHarness\\
\midrule
USB-A & 0/6 & 3/6\\
Type-C & 1/6 & 5/6\\
Two-prong plug & 0/6 & 6/6\\
\midrule
Ever met criteria & 3/18 & 14/18\\
Terminal success & 1/18 & \textbf{14/18}\\
\midrule
Net depth gain (mm) & 0.08 & 3.37\\
Final tilt ($\degA$) & 5.85 & 2.00\\
Peak force component (N) & 2.90 & 3.13\\
Peak wrist torque norm (N\,m) & 1.14 & 0.42\\
Simulated time (s) & 30.00 & 18.39\\
\bottomrule
\end{tabular*}
\end{table}

InsertHarness ended deeper and less tilted than fixed admittance in every pair, including those where neither method succeeded (Fig.~\ref{fig:depths}). Median peak torque was lower, but median peak force component was slightly higher (Table~\ref{tab:heldout}). A reduction in bending load should not be interpreted as a uniform reduction in contact force.

\lead{Recovery over several actions}
In a separate held-out USB-A trial at $+4\degA$, tilt fell from $4.083\degA$ after probing to $3.332\degA$ after the first correction. Depth briefly decreased from $7.319\mm$ to $7.265\mm$, then rose to $8.901\mm$ during the next feed. Six corrections and interleaved feeds produced a terminal depth of $17.780\mm$. Fixed admittance ended at $6.820\mm$. A metric based solely on progress during a rotation would penalize the withdrawal that preceded realignment.

\lead{Failures and timing}
At tilt magnitudes of $3.5\degA$, $4\degA$, and $5\degA$, InsertHarness succeeded on 5/6, 6/6, and 3/6 starts, respectively. All four failures fell short of depth. Both USB-A trials at $5\degA$ exhausted the motion budget, including one that ended only $0.566\mm$ short. USB-A at $+3.5\degA$ and Type-C at $+5\degA$ ended without a completed rotation after insufficient unloading. Across all starts, the agent made 225 model calls. Median elapsed wall time was 55.55\,s, including inference. The 30\,s cap concerns simulated motion only.

\subsection{Can the Agent Recognize a Successful Insertion?}
A controller can reach the geometric criterion and later lose it. Fixed admittance reached the criterion on three starts and retained it on one. In the original paired evaluation, InsertHarness retained all 14 physical successes but explicitly confirmed only three. All three positive declarations were on USB-A. The five Type-C and six two-prong successes went unconfirmed. This discrepancy motivated the active seating check.

\begin{table}[t]
\caption{Recognition of physical success on the same 18 initial conditions. The follow-up uses active verification. Its confirmation counts are available in aggregate.}
\label{tab:confirm}
\tabstyle
\begin{tabular*}{\linewidth}{@{\extracolsep{\fill}}lrrr@{}}
\toprule
Evaluation & Physical & Confirmed successes & Recall\\
\midrule
Original recovery & 14/18 & 3/14 & 21.4\%\\
With bottom check & 14/18 & \textbf{13/14} & \textbf{92.9\%}\\
\bottomrule
\end{tabular*}
\end{table}

In the follow-up with \tools{verify\_bottom} enabled, the agent correctly confirmed 13 of 14 physical successes (Table~\ref{tab:confirm}). Physical success remained 14/18 in aggregate. The counts do not establish whether the same 14 cases succeeded in both evaluations. Declarations for the four follow-up failures are unavailable, leaving the false-positive rate, precision, and overall accuracy unknown. The comparison cannot separate the effects of repeated touch and lateral testing. Because the check itself moves the part, a future evaluation should score the state both immediately before and after verification. This would distinguish recognizing a seated part from completing the insertion during the check.

\section{Discussion}
\lead{What the agent needs to see}
An interface that returns only the state after a reversible probe can remove the information the agent requested. Preserving the intermediate endpoint changed the choices observed here, even when the raw values were left for the agent to interpret. This result argues for recording which motion produced each sample. It gives weaker support for any particular analytic summary. A deterministic rule using the same signed measurements might also recover these cases. The experiment does not establish that a language model is necessary.

\lead{What transfers across parts}
The tip reference, signed excitation, and stop measurements are common to the three connectors. The geometry needed to interpret them still depends on the task. A single estimated midpoint cannot reveal whether both prongs satisfy a depth tolerance. Likewise, a connector with a latch can resist lateral motion before mating. Mechanical seating alone does not establish electrical continuity. A task-specific completion test may need another sensor or a functional check.

\lead{Limits of the evaluation}
The recovery benchmark starts after privileged centering. It does not measure autonomous pickup, visual search from an unknown pose, or the probability of reaching the handoff. Randomized in-hand translations are fixed during a trial. Slip would change the lever and invalidate both the depth estimate and the pivot. The held-out sweep covers both signs about one hand-frame axis, with one seed per signed angle and connector. Repeated model draws, mixed-axis errors, and real hardware remain untested in this comparison. Real deployment requires separate validation of sensing, contact limits, and timing.

\section{Conclusion}
InsertHarness lets a frozen agent ask which motion relieves a stalled insertion and whether a subsequent stop is consistent with seating. On shared development starts, the largest gain came from exposing what happened during the probe. On 18 new paired starts, the full system recovered 14 insertions. Revisiting those starts with active verification yielded 13 correct confirmations among 14 physical successes.

\IEEEtriggeratref{13}
\bibliographystyle{IEEEtran}
\bibliography{references}
\end{document}